\documentclass[letterpaper]{article}
\usepackage{ijcai27}
\usepackage{times}
\usepackage[T1]{fontenc}
\usepackage{url}

\usepackage[utf8]{inputenc}
\usepackage[small]{caption}
\usepackage{graphicx}
\usepackage{amsmath}
\usepackage{amssymb}
\usepackage{booktabs}
\usepackage[table]{xcolor}
\definecolor{accent}{HTML}{00796F}
\definecolor{wash}{HTML}{E7F4F1}
\usepackage[hidelinks]{hyperref}
\hypersetup{
  pdftitle={TerraPlan: An Agentic Terrain Adaptation Framework for Robot Navigation Across Platforms},
  pdfauthor={Zhenfeng Gan, ZhongYang Wu, Zilong Chen, Yanbo Chen, Xueqian Wang, Houde Liu}
}
\newcommand{\paperheading}{TerraPlan: An Agentic Terrain Adaptation Framework\\for Robot Navigation Across Platforms}
\title{\paperheading}
\author{%
  Zhenfeng Gan$^{*}$\qquad ZhongYang Wu$^{*}$\qquad Zilong Chen$^{*}$\\[3pt]
  Yanbo Chen\qquad Xueqian Wang$^{\dagger}$\qquad Houde Liu%
  \affiliations
  {\normalsize $^{*}$Equal contribution.\qquad $^{\dagger}$Corresponding author.}%
}
\begin{document}
\maketitle
\pagestyle{plain}\thispagestyle{plain}
\begin{abstract}
Planners often use LiDAR elevation maps to assess terrain. A shrub can look as tall as a rock, yet pushing through flexible branches may cost less energy than a detour. TerraPlan learns crossing costs from experience, preserves local slopes and can replan after probing uncertain ground. We test this framework on a wheeled vehicle, a quadruped and an Articulate Tracked Robot (ATR). For the ATR, our Path--Flipper Policy (PF-Policy) learns paths from linked quasi-static poses and flipper motions from recorded commands aligned by distance. One selected expert predicts both angles along the path. On 272 simulated goals used for model selection, PF-Policy achieves 93.75\% success, versus 87.50\% for geometric planning and 92.28\% for reinforcement learning. With PF-Policy fixed, terrain adaptation adds 3.31 percentage points.
\end{abstract}

\section{Introduction}
A route can span pavement, loose soil and rocky slopes. Wheels roll, legs seek footholds and tracks spread the load.

Traversal requires both planning and control. The planner selects a crossing and the controller executes it. A wheeled unmanned ground vehicle (UGV) can track a route with a pursuit controller~\cite{macenski2023rpp}. A quadruped can translate velocity commands into steps~\cite{lee2020locomotion,miki2022learning}. An Articulate Tracked Robot (ATR) must also coordinate the short tracks at either end of its chassis, called flippers. At a ramp the front flippers must rise while the rear pair still supports the body on level ground.

A shrub and a rock may have the same height. A robot may save energy by crossing the shrub yet need to skirt the rock. Flattening all traversable surfaces would also erase ramp profiles. TerraPlan's shared \emph{agentic terrain harness} learns crossing costs from each platform's experience. It preserves local slopes and can revise a route after probing uncertain ground.

\begin{figure*}[!t]
\centering\includegraphics[width=\linewidth]{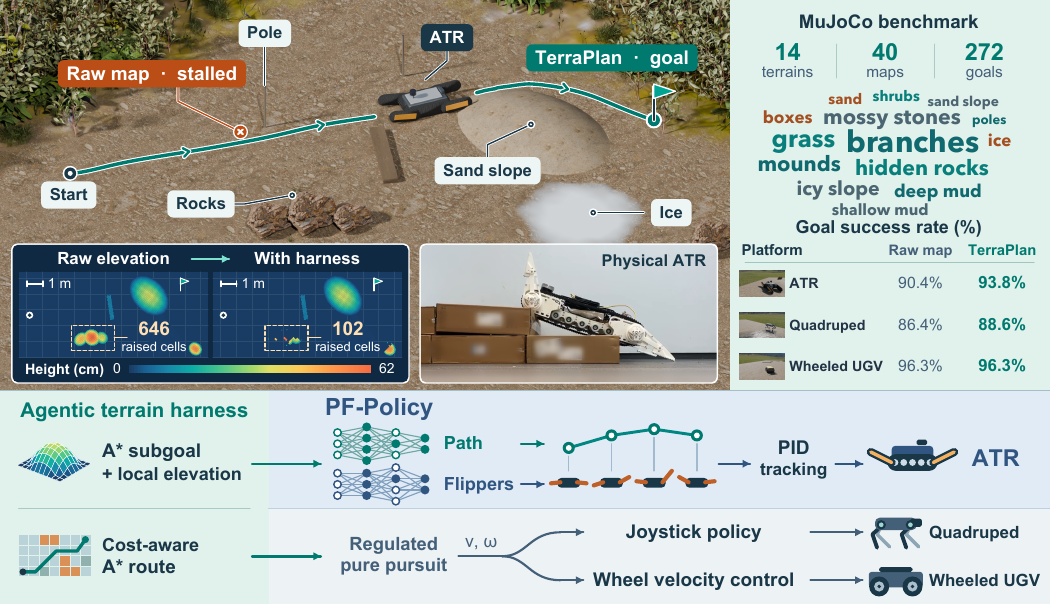}
\caption{TerraPlan overview. The harness uses height and visual labels to plan routes for three platforms. The UGV and quadruped follow the route. On the ATR, PF-Policy maps a subgoal, local heights, initial angles and horizon to a path and flipper angles for PID tracking. Goal success rate is the share of 272 goals reached within 0.3\,m per robot across 40 simulated maps and 14 terrain types.}
\label{fig:overview}
\end{figure*}

For the ATR, a change in approach shifts where the flippers must rise. To avoid searching over quasi-static poses at each update, we perform the search offline. Our Path--Flipper Policy (PF-Policy) learns to predict a local path and flipper angles for a tracking controller. Figure~\ref{fig:overview} shows how the harness connects to each platform. We make three contributions.

\noindent\textbf{1. Training data from quasi-static poses.} We link poses from independent settling trials, check transitions and label variable-length paths with flipper angles and feasibility.

\noindent\textbf{2. Path--Flipper Policy.} A learned path ends at the route subgoal. We align recorded actions by distance and select one expert for the entire sequence of front and rear angles.

\noindent\textbf{3. A cross-platform agentic terrain harness.} The harness calibrates costs per robot, preserves slopes and can replan after contact. We evaluate it across 14 terrain types. The quadruped and UGV track the resulting route with their own controllers. For the ATR, the harness supplies PF-Policy with a route subgoal and a local elevation map.

\section{Related Work}
\subsection{Terrain Perception and Navigation}
A map can describe a slope accurately~\cite{fankhauser2018elevation,miki2022gpu} yet say little about whether the soil will support a robot. MEM~\cite{erni2023mem} adds semantic layers to elevation maps. TartanDrive~\cite{triest2022tartan} pairs off-road imagery with vehicle motion. Such observations let robots learn from foothold feedback~\cite{wellhausen2019where}, driving events~\cite{kahn2021badgr} or vibration~\cite{castro2023feel}. STERLING~\cite{karnan2023sterling} learns a shared representation from vision and proprioception.

The same terrain can yield different outcomes under different locomotion policies~\cite{frey2022policy}. Route planners can compare predicted speeds~\cite{cai2022risk} or the energy and time needed to cross~\cite{eder2023energy}. VERN~\cite{vern2023} distinguishes pliable vegetation from rigid obstacles, WVN~\cite{frey2023wvn} learns from experience and ROAM~\cite{miki2026roam} uses semantic risk to guide locomotion.

Visual policies can span robots~\cite{shah2023vint} and switch between exploration and goal seeking~\cite{sridhar2024nomad}. In modular systems such as Navigation2~\cite{macenski2020nav}, a planner can revise a route as evidence arrives. Probes test support~\cite{haddeler2022probe}, and VLM-GroNav~\cite{elnoor2025vlm} uses proprioception to update global and local plans. A decision to cross still leaves a geometric question. Flexible branches can bend away, but a ramp must remain visible to the local planner.

\subsection{Motion Planning for the ATR}
\paragraph{Geometric planning.}
Planners assign flipper angles along a 3D path~\cite{colas20133d}, search configuration space~\cite{yuan2019rescue,yuan2020terrain} or combine pose prediction with dynamic programming~\cite{chen2023geo}. Finer sampling multiplies transition checks. Static support alone cannot predict slip or impact between poses.

\paragraph{Trajectory optimisation.}
Contact constraints couple body motion to external forces~\cite{posa2014contact}. Planar models capture the switch from driving to climbing~\cite{xu2024hybrid}. Language can guide cost and constraint updates in predictive control~\cite{gan2026astril}. The control period limits the horizon and contact alternatives an online solver can explore.

\paragraph{Reinforcement and imitation learning.}
Flipper controllers can learn under safety constraints~\cite{pecka2016autonomous}, select templates from demonstrations~\cite{azayev2022autonomous} or learn action values with deep Q-learning~\cite{pan2023control}. Inertial and joint feedback support reactive recovery~\cite{cihala2026mapless}. FTR-Bench~\cite{zhang2025ftr} compares reinforcement learning algorithms for flipper control. Reward design affects transfer. A pitch penalty tuned on level ground may discourage the lift needed to climb stairs.

\section{Method}
TerraPlan selects a global route for each platform. For the ATR, we train PF-Policy as an end-to-end local planner in two stages. It maps local elevation, robot state and a route subgoal directly to a sequence of body poses and flipper angles for the tracking controller.

\subsection{Problem Definition}
Given a world-frame start pose $P_s=(X_s,\Psi_s)$ with planar position $X_s$ and heading $\Psi_s$, the robot must reach position $G$ across terrain of varying height and material. The harness uses A*~\cite{hart1968astar} to plan a global route $R$ from $X_s$ to $G$ and can revise it after contact. The UGV and quadruped track $R$ with existing controllers.

For the ATR, each query starts at body-frame pose $p_0=(0,0,0)$ with measured flipper angles $a_0$. Given a subgoal $g=(g_x,g_y,g_\psi)$ on $R$ in this frame, PF-Policy plans $K\le12$ waypoints $p_j=(x_j,y_j,\psi_j)$ and front and rear angles $a_j=(a_{jf},a_{jr})$, with $p_K=g$.

\begin{figure}[!t]
\centering\includegraphics[width=\linewidth]{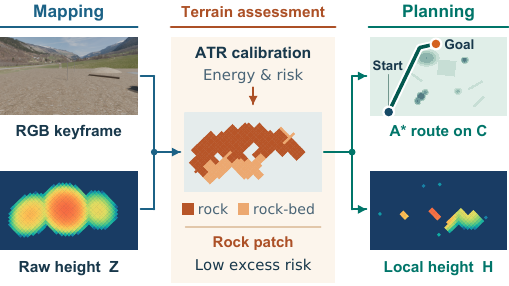}
\caption{Terrain adaptation on the map in Figure~\ref{fig:overview}. Registered RGB views and elevation identify a rock patch. The ATR calibration informs both the cost map $C$ for A* and the local height map $H$ for PF-Policy. The lower panels show the same patch before and after filtering.}
\label{fig:harness}
\end{figure}
\begin{figure}[!b]
\centering\includegraphics[width=\linewidth]{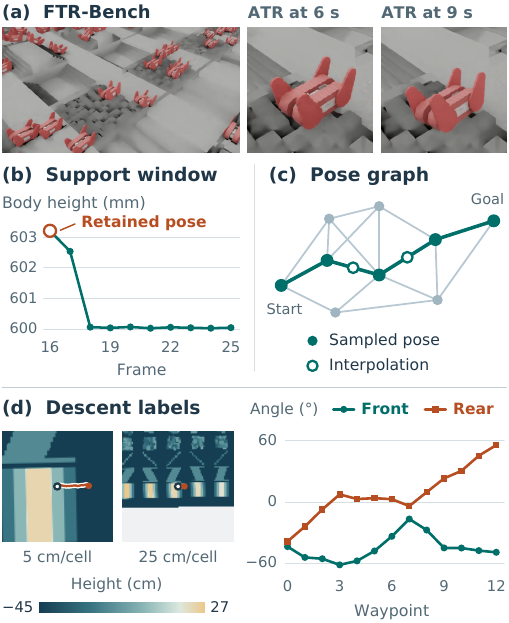}
\caption{From FTR-Bench trials to PF-Policy targets. (a) Parallel trials and two views of one settling ATR. (b) In a separate log, frames 16--25 pass the support test. We keep frame 16. (c) The graph links quasi-static poses. Open circles denote interpolation. (d) A descent pairs two elevation crops with angles at 13 waypoints.}
\label{fig:window}
\end{figure}

\begin{figure*}[t]
\centering\includegraphics[width=\linewidth]{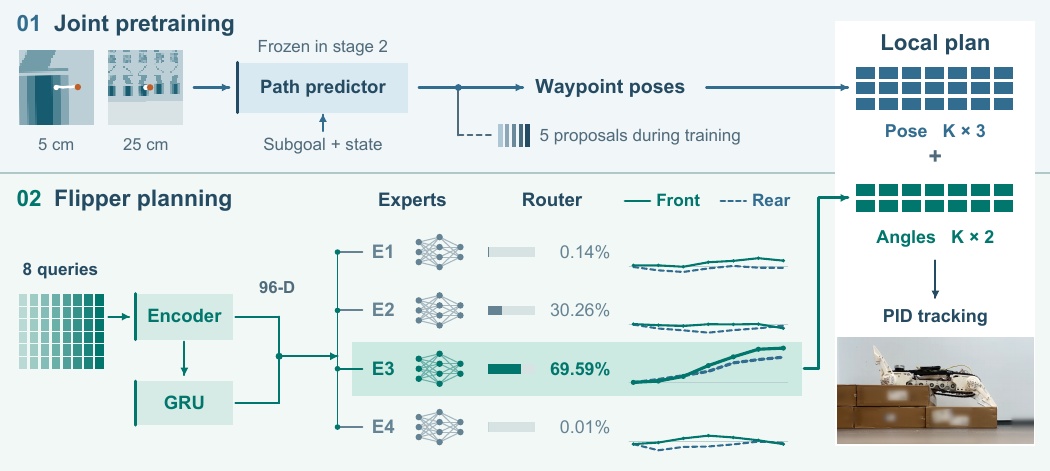}
\caption{After joint pretraining, we freeze the path predictor and train the flipper planner. Each column of the local plan pairs a pose with two angles. In the simulated sand-slope example, the router selects E3 (69.59\%) for all seven waypoints. The photograph shows PID tracking in a separate hardware trial.}
\label{fig:arch}
\end{figure*}

\subsection{Agentic Terrain Harness}
In Figure~\ref{fig:overview}, a smooth sand slope must remain visible to the flipper planner even where the route permits passage. The harness separates the global cost $C$ from the local elevation $H$ (Figure~\ref{fig:harness}). SAN~\cite{xu2023san} labels RGB keyframes with RELLIS-3D and RUGD classes~\cite{jiang2021rellis,wigness2019rugd}. Camera poses and depth project labels onto the grid. Each cell $v$ receives a class $c(v)$ by inverse-range voting. We fit a class table per platform on 40 training maps and reuse it on new maps. Relative energy per metre $\rho_c$ and excess failure rate $b_c$ both use the most frequently sampled class as reference. The same rules filter low-risk rock returns for the ATR and block the patch for the other robots.

With at least eight samples, $b_c\ge0.25$ marks a class as blocked. Filtering requires at least 30 samples, $b_c<0.05$ and a non-surface label. A* avoids blocked cells $\mathcal B$ and adds excess energy to the geometric cost $C_0$. For the ATR, a local residual $\eta$ distinguishes smooth slopes from isolated height returns in cells eligible for filtering. With raw elevation $Z$ and Gaussian kernel $G_2$ of standard deviation two cells, we use $[x]_+=\max(x,0)$ and compute
\begin{align}
 C(v)&=C_0(v)+[\rho_{c(v)}-1]_+,\quad v\notin\mathcal B,\\
 \eta&=\sqrt{\operatorname{Avg}_{7\times7}[(Z-G_2*Z)^2]} .
\end{align}
We preserve $Z$ where $Z>0.03$\,m and $\eta<0.006$\,m. Other eligible cells are set to ground level. The resulting $H$ retains the 35\,cm slope and removes 544 of 646 raised cells in the marked patch. With probing enabled, the robot tests uncertain patches on approach. Rigid contact or sinkage above 80\% of chassis clearance blocks the patch. Otherwise the harness opens it. Both decisions trigger replanning (Supplement~\ref{app:platform}).

\subsection{Constructing PF-Policy Training Data}
\label{sec:windows}
\paragraph{Sampling quasi-static poses.}
We run FTR-Bench~\cite{zhang2025ftr} in Isaac Lab~\cite{isaaclab2025} on Isaac Sim (Figure~\ref{fig:window}a). We place the ATR above the terrain, hold its flipper targets and set drive and turn rates to zero. We record frames 0--40 as it settles. At frame $i$, track and flipper samples within 30\,mm of the terrain define a planar convex hull $\mathcal P_i$. We use the projected body origin $o_i$ as a centre-of-mass proxy. For roll $\phi_i$ and pitch $\theta_i$, set $\chi_i=1$ if
\begin{equation}
o_i\in\mathcal P_i,\quad |\mathcal P_i|\ge0.05\,{\rm m}^2,\quad
\max(|\phi_i|,|\theta_i|)\le75^\circ ,
\end{equation}
and zero otherwise. We keep the measured pose and angles at the start of the first ten consecutive passes (Figure~\ref{fig:window}b),
\begin{equation}
t^*=\min\left\{t\in\{0,\ldots,31\}:\sum_{i=t}^{t+9}\chi_i=10\right\}.
\end{equation}
We call the retained pose \emph{quasi-static} because support persists over this window. We discard trials without a qualifying window (Supplement~\ref{app:data}).

\paragraph{Linking poses.}
We connect nearby poses by directed edges that respect travel direction, terrain and articulation limits (Figure~\ref{fig:window}c). For direct search we use A* on this graph. Edges span 7--15\,cm, with up to $18^\circ$ change per flipper and $20^\circ$ body rotation. The cost penalises abrupt flipper motion over short distances. For spacing $\Delta s$ in metres and angle change $\Delta a$ in degrees, the edge cost adds a gradient penalty to the motion and terrain cost $e_0$,
\begin{equation}
e(u,v)=e_0(u,v)+2\left[\frac{\|\Delta a\|_\infty}{90\,\Delta s}-1\right]_+^2 .
\label{eq:link}
\end{equation}
Supplement~\ref{app:data} details the graph search and the dynamic programme for route-conditioned sequences.

\paragraph{Labelling a path.}
Waypoint 0 defines the local frame and $a_0$. We crop two $91\times91$ elevation grids at 5 and 25\,cm spacing with validity channels. Waypoints 1 through $K$ supply demonstration targets $(p_j,a_j)$ with $g=p_K$ (Figure~\ref{fig:window}d). Of 20,931 windows, 20,136 supply 97,472 imitation actions and 795 supply only negative feasibility labels.

\subsection{PF-Policy Architecture and Training}
At each query, the path branch takes two crops of $H$, $g$, $a_0$ and $K$. The flipper planner uses recent observations to assign angles along the predicted path (Figure~\ref{fig:arch}). The ATR tracks a prefix before replanning.

\paragraph{Stage 1. Goal-anchored path prediction.}
The path follows a straight reference to $g$ with learned corrections for terrain. We set $u_j=j/K$ and $\beta_j=4u_j(1-u_j)$ so that corrections peak midway and vanish at the subgoal. Training takes $g$ from the final demonstration pose. At deployment, the global route supplies $g$. The network predicts position and heading residuals $\delta_j^{xy}$ and $\delta_j^\psi$,
\begin{align}
p_j^{xy}&=u_jg^{xy}+0.25 \beta_j\,\delta_j^{xy},\\
\psi_j&=\operatorname{wrap}(u_jg_\psi+0.5 \beta_j\,\delta_j^\psi).
\end{align}
The fine crop locates changes in ground height near the tracks. The coarse crop places those changes relative to the subgoal. A shared decoder reads both scales together with $g$, $a_0$ and $K$ to predict corrections along the path. During pretraining, a second predictor proposes a reference flipper sequence. A head samples the terrain under and beside the predicted path to propose four alternatives. Demonstrations supervise the path and angles. All windows supervise feasibility. We then freeze the path predictor and replace the proposal head with the flipper planner.

\paragraph{Stage 2. Learning when to move the flippers.}
As the ATR leaves a slope, the ground ahead may already be level while the rear flippers still support the chassis. A gated recurrent unit (GRU)~\cite{cho2014gru} uses the last eight queries to distinguish this transition from steady travel. Two valid approaches to the same slope can also require different lift points. Averaging their angles may leave too little lift at either point. We use a mixture of experts~\cite{jacobs1991experts,shazeer2017moe}. Each of four experts predicts a complete sequence. A router uses the current observation and GRU state to assign probabilities $\pi_k$ and selects one expert for all $K$ waypoints at inference.

\paragraph{Offline supervision.}
Quasi-static poses capture support but give little information about when to release it. We distil a teacher policy~\cite{rusu2016policy} trained with soft actor-critic (SAC)~\cite{haarnoja2018sac}. We pair the teacher's flipper commands with planner observations from 378 successful runs. The flipper planner learns from these 43,424 saved queries and the base data.

To align actions across speeds, let $s(t)$ be cumulative planar distance. For tracking query $t$ and waypoint $j$, we take the first command recorded at or beyond
\begin{equation}
s_j^\star=s(t)+\max(0,0.12j-0.10)\ {\rm m}.
\label{eq:align}
\end{equation}
We mask padded waypoints so that each demonstration contributes only its valid prefix. For masked angle and first-difference loss $L_k$, expert $k$ receives weight
\begin{equation}
r_k=\operatorname{stopgrad}\left(
\frac{\pi_k\exp(-L_k/0.1)}{\sum_l\pi_l\exp(-L_l/0.1)}\right).
\end{equation}
The first-difference term matches changes between adjacent targets. At deployment the frozen path predictor and the flipper planner (about 120k parameters) map local observations and a route subgoal to a path and paired flipper angles. The controller tracks these references (Supplement~\ref{app:paths}).

\section{Experiments}\label{sec:protocol}
We compare ATR flipper planners on matched goals, then test plan tracking on hardware. With each controller fixed, we compare terrain models and isolate the effects of static adaptation and probing.

\subsection{Benchmark and Protocol}
Following Verti-Bench~\cite{xu2025verti} and FTR-Bench~\cite{zhang2025ftr}, we vary both surface material and obstacle shape. Hidden rocks and mud test route choice. Slopes and steps test flipper timing.

\paragraph{Terrain and goals.}
Our benchmark in MuJoCo~\cite{todorov2012mujoco} spans shrubs, grass, cardboard piles, overhanging branches, shallow and deep mud, ice, sand, icy and sandy slopes, thin poles, shrubs hiding rocks, dirt mounds and moss-covered stones. Spring hinges model vegetation. Boxes weigh 0.5\,kg. Bekker--Wong soil mechanics~\cite{bekker1969introduction,wong2008theory} include belly drag when sinkage exceeds ground clearance. Both mud depths share size and placement distributions. Position determines texture and water film to avoid revealing depth.

We use 80 development maps (526 goals), including 40 for ATR policy development. On 40 diagnostic maps (266 goals), we observed erased slopes and flippers remaining raised after crossings. After addressing these failures we froze the harness and generated 40 maps with 272 goals, including 192 terrain-tagged and 80 general goals. We selected the ATR checkpoint from about ten candidates on this suite. These maps are held out for the quadruped and UGV.

\paragraph{Calibration and evaluation.}
We calibrate each platform on separate training drives (320 for the ATR and 1,200 each for the other robots). Methods share the same map per goal. Probes update only the current scene.

\paragraph{Platforms and perception.}
The ATR uses static adaptation. We test probes on the quadruped and UGV. Regulated pure pursuit~\cite{macenski2023rpp} supplies velocities to a MuJoCo Playground joystick policy~\cite{zakka2025playground} on the quadruped and to wheel servos on the UGV. All visual methods use the same views and simulated depth for projection. We retrain WVN on the same drives using DINO features~\cite{caron2021dino}. ROAM uses Qwen and its published prompt. The oracle uses ground-truth terrain labels (Supplement~\ref{app:platform}).

\begin{figure}[!t]
\centering\includegraphics[width=\linewidth]{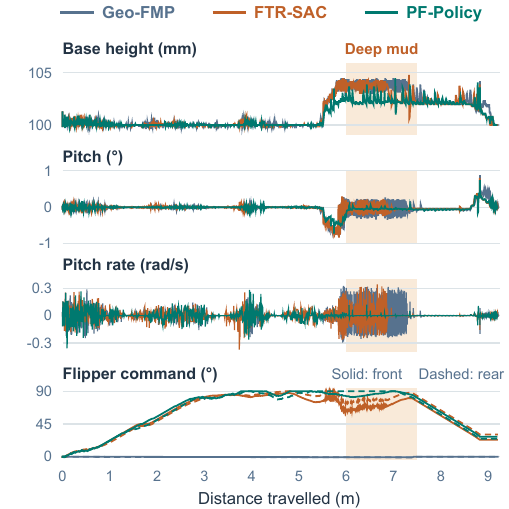}
\caption{A deep-mud run chosen for a large pitch-rate reduction relative to Geo-FMP. Shading spans 6--7.5\,m along each track. The bottom panel shows front and rear commands.}
\label{fig:trace}
\end{figure}

\begin{figure}[!t]
\centering\includegraphics[width=\linewidth]{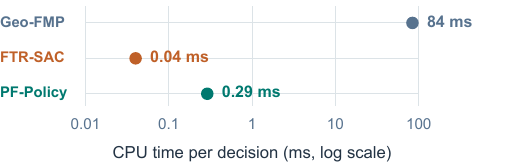}
\caption{Single-core time per flipper decision on a log scale. The methods update at different rates.}
\label{fig:time}
\end{figure}
\begin{figure*}[!t]
\centering\includegraphics[width=\linewidth]{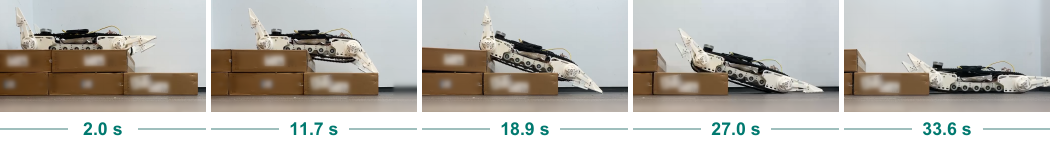}
\caption{The ATR descends two cardboard steps using PF-Policy for planning and PID for tracking. Times refer to one continuous recording. We crop the frames and blur the box labels and background.}
\label{fig:descent}
\end{figure*}

\subsection{Evaluation Metrics}
\paragraph{1. Terrain harness.}
We use a distance threshold~\cite{anderson2018evaluation}. For $N=272$ matched goals let $s_i=1$ if the robot reaches within 0.3\,m of goal $i$ and zero otherwise. Let $n_{10}$ and $n_{01}$ count gains and losses relative to raw maps. We report success rate (\%) and paired change (percentage points),
\begin{equation}
 S=\frac{100}{N}\sum_i s_i,\qquad
 \Delta S=\frac{100}{N}(n_{10}-n_{01}).
\end{equation}
We bootstrap paired goals 4,000 times for 95\% intervals~\cite{efron1979bootstrap}. Incidents include rigid chassis contacts, tip-overs and falls. Energy per attempt includes failed runs and a fixed simulated charge $e_p$ per probe. For run duration $T_i$, probe count $n_i$ and actuator power $P_{ij}$,
\begin{equation}
\bar E=\frac{1}{N}\sum_i\left(\int_0^{T_i}\sum_j|P_{ij}(t)|\,dt+n_i e_p\right).
\end{equation}
Each probe adds 4\,s and an assumed 60\,J for the quadruped or 25\,J for the UGV (Supplement~\ref{app:platform}).

\paragraph{2. PF-Policy.}
We compare arrivals on all goals and body motion on 198 common successes (Supplement~\ref{app:policy}). For each run with $M$ samples we compute
\begin{equation}
 A(x)=\frac{1}{M}\sum_{t=1}^{M}|x_t|,\quad
 x\in\{v_z,\omega_x,\omega_y,\omega_z\}.
\end{equation}
We average these run means for vertical speed (AHS) and roll, pitch and yaw rates. We also measure traversal time and single-core latency per flipper decision.

\subsection{PF-Policy on Mixed Terrain}\label{sec:pfexp}
\begin{table}[t]\centering\small
\renewcommand{\arraystretch}{1.10}
\setlength{\tabcolsep}{2pt}
\def\resulttab{\begin{tabular}{lrrrrrr}
\toprule
Policy & SR (\%) & AHS & Roll & Yaw & Time & ms \\
\midrule
Geo-FMP & 87.50 & .0133 & .0133 & .0362 & 60.8 & 84 \\
FTR-SAC & 92.28 & .0111 & .0120 & .0341 & 57.9 & \textbf{0.04} \\
\rowcolor{wash}PF-Policy & \textbf{93.75} & \textbf{.0106} & \textbf{.0114} & \textbf{.0329} & \textbf{57.6} & 0.29 \\
\bottomrule
\end{tabular}}
\setlength{\tabcolsep}{0pt}
\settowidth{\dimen0}{\resulttab}
\setlength{\tabcolsep}{\dimexpr(\linewidth-\dimen0)/14\relax}
\resulttab
\caption{ATR success rate (SR) on 272 goals. On 198 shared successes we report mean absolute vertical speed (AHS, m/s), roll and yaw rates (rad/s) and time (s). The last column gives single-core time per flipper decision. See Supplement~\ref{app:policy} for additional metrics.}
\label{tab:motion}
\end{table}

\paragraph{Fixed terrain harness.}
All three methods share the path planner and driving controller. The baselines replace only the flipper targets at the tracking interface. We implement Geo-FMP following Chen et al.~\cite{chen2023geo}. It samples the sagittal profile from 1\,m behind to 2.5\,m ahead every 5\,cm and replans after 0.2\,m or $10^\circ$ of heading change. We retrain FTR-SAC~\cite{zhang2025ftr} in MuJoCo on 200 scenes with 256 parallel environments for 30,000 iterations. It acts at 20\,Hz. PF-Policy predicts up to 12 angle pairs every 0.5\,s.

\paragraph{Arrivals and motion.}
With flipper targets as the only change, PF-Policy reaches 93.75\% of goals (Table~\ref{tab:motion}), exceeding Geo-FMP by 6.25 percentage points and FTR-SAC by 1.47 points.

We separate the 192 goals tagged by terrain from the 80 general goals to see where the difference arises. PF-Policy reaches 93.75\% in each group. Geo-FMP reaches 88.54\% and 85.00\%, respectively. FTR-SAC nearly matches PF-Policy on tagged goals (93.23\%) and reaches 90.00\% on general goals. Three of the four net gains over FTR-SAC thus come from general goals.

On the 198 shared successes, PF-Policy reduces mean absolute vertical speed by 20\% relative to Geo-FMP and 5\% relative to FTR-SAC. Its mean absolute vertical speed is lower on 84.3\% and 61.1\% of paired goals, respectively. It also has the lowest mean roll and yaw rates. Geo-FMP has the lowest mean pitch rate and FTR-SAC the lowest peak angular speed and linear acceleration (Supplement~\ref{app:policy}).

\paragraph{Flipper timing in deep mud.}
Figure~\ref{fig:trace} aligns all three runs by distance travelled. At 6\,m, Geo-FMP commands both flippers to within one degree of level. FTR-SAC commands $63^\circ$ and $74^\circ$, while PF-Policy has already raised the front and rear targets to $83^\circ$ and $90^\circ$. The time to cross the shaded segment differs sharply across planners. Covering these 1.5\,m takes 80.25\,s with Geo-FMP, 35.15\,s with FTR-SAC and 9.95\,s with PF-Policy.

Across all ten shared deep-mud successes, PF-Policy has a 23\% lower mean absolute pitch rate than Geo-FMP and a 17\% lower rate than FTR-SAC. The illustrated crossing accounts for much of this difference. On the other nine goals, the three means lie within 0.0011\,rad/s of each other (Supplement~\ref{app:policy}). The more consistent improvement across terrains is in vertical motion.

\paragraph{Decision cost.}
The PF-Policy flipper planner takes 0.29\,ms per query. Geo-FMP takes a median of 84\,ms (maximum 117\,ms) and FTR-SAC takes 0.04\,ms (Figure~\ref{fig:time}). These are component timings at different update rates. They exclude perception and route search.

\paragraph{Geometric courses.}
With semantic adaptation disabled, PF-Policy reaches 95.09\% on 163 geometric courses, between Geo-FMP (93.25\%) and FTR-SAC (96.32\%) (Supplement~\ref{app:policy}).

\subsection{Hardware Validation}
A proportional--integral--derivative (PID) controller tracks the path and flipper angles planned by PF-Policy (Figure~\ref{fig:descent}). At 11.7\,s the front flippers reach the lower step while the rear pair rests on the upper one. At 27.0\,s the front reaches the floor and the rear remains on the lower step. Both main tracks reach the floor by 33.6\,s. The two angle sequences let the rear pair maintain support while the front pair reaches down.

\begin{table*}[t]\centering\small
\renewcommand{\arraystretch}{1.10}
\setlength{\tabcolsep}{2pt}
\def\resulttab{\begin{tabular}{llrrrrr}
\toprule
Platform / controller & Map input & Success (\%) $\uparrow$ & $\Delta$ (pp) & 95\% CI (pp) & Energy (kJ) $\downarrow$ & Incidents $\downarrow$ \\
\midrule
ATR & Raw map & 90.44 & -- & -- & 7.16 & 7 \\
\textit{PF-Policy} & WVN & 91.54 & $+1.10$ & $[-2.6,\,+4.8]$ & 8.48 & 3 \\
 & ROAM & 84.93 & $-5.51$ & $[-9.9,\,-1.1]$ & 7.77 & 14 \\
\rowcolor{wash}
 & \textbf{TerraPlan} (static) & \textbf{93.75} & $+3.31$ & $[+0.4,\,+6.2]$ & 6.82 & 7 \\
\addlinespace[1pt]
 & Oracle labels & 94.12 & $+3.68$ & $[-0.4,\,+7.7]$ & 6.30 & 1 \\
\midrule
Quadruped & Raw map & 86.40 & -- & -- & 1.38 & 14 \\
\textit{Joystick policy} & WVN & 84.93 & $-1.47$ & $[-5.1,\,+2.2]$ & 1.40 & 7 \\
 & ROAM & 81.25 & $-5.15$ & $[-8.8,\,-1.1]$ & 1.24 & 27 \\
\rowcolor{wash}
 & \textbf{TerraPlan} (static) & 88.24 & $+1.84$ & $[+0.0,\,+4.0]$ & 1.27 & 14 \\
\rowcolor{wash}
 & \textbf{TerraPlan} (+ probe) & \textbf{88.60} & $+2.21$ & $[+0.0,\,+4.4]$ & 1.28 & 13 \\
\addlinespace[1pt]
 & Oracle labels & 92.65 & $+6.25$ & $[+2.2,\,+10.7]$ & 1.04 & 7 \\
\midrule
Wheeled UGV & Raw map & \textbf{96.32} & -- & -- & 0.65 & 3 \\
\textit{Regulated pure pursuit} & WVN & 94.85 & $-1.47$ & $[-3.3,\,+0.0]$ & 0.70 & 3 \\
 & ROAM & 88.60 & $-7.72$ & $[-11.0,\,-4.4]$ & 0.64 & 19 \\
\rowcolor{wash}
 & \textbf{TerraPlan} (static) & \textbf{96.32} & $+0.00$ & $[-1.1,\,+1.1]$ & 0.66 & 4 \\
\rowcolor{wash}
 & \textbf{TerraPlan} (+ probe) & \textbf{96.32} & $+0.00$ & $[-1.1,\,+1.1]$ & 0.67 & 4 \\
\addlinespace[1pt]
 & Oracle labels & 97.43 & $+1.10$ & $[+0.0,\,+2.6]$ & 0.67 & 0 \\
\bottomrule
\end{tabular}}
\setlength{\tabcolsep}{0pt}
\settowidth{\dimen0}{\resulttab}
\setlength{\tabcolsep}{\dimexpr(\linewidth-\dimen0)/14\relax}
\resulttab
\caption{Success over 272 goals per platform. Each block holds the controller fixed. Changes from the raw map are in percentage points (pp) with paired 95\% bootstrap intervals. Energy includes failures and probe charges. Bold marks the best non-oracle rate. The ATR uses static adaptation.}
\label{tab:main}
\end{table*}

\subsection{Terrain Harness Across Platforms}
TerraPlan has the highest non-oracle success rate on the ATR and quadruped and matches the raw map on the UGV (Table~\ref{tab:main}). The strongest visual baseline, WVN, trails by 2.21, 3.68 and 1.47 points respectively. On the ATR, WVN records fewer incidents (three versus seven) but uses 8.48\,kJ per attempt versus 6.82\,kJ. On the quadruped the oracle still leads by 4.04 points, suggesting room to improve visual classification.

\begin{figure}[!t]
\centering\includegraphics[width=\linewidth]{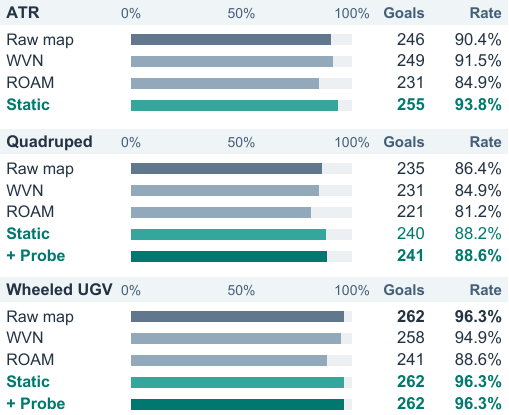}
\caption{Absolute success rates on the same 272 goals, rounded to one decimal place. Each block holds the controller fixed. The quadruped and UGV also test active probing.}
\label{fig:effects}
\end{figure}
\subsection{Harness Ablations with Fixed Policies}
\begin{table}[t]\centering\small
\renewcommand{\arraystretch}{1.10}
\setlength{\tabcolsep}{2pt}
\def\resulttab{\begin{tabular}{lrrrr}
\toprule
&\multicolumn{2}{c}{Quadruped}&\multicolumn{2}{c}{UGV}\\
\cmidrule(lr){2-3}\cmidrule(lr){4-5}
Variant & SR (\%) & Inc. & SR (\%) & Inc.\\
\midrule
Raw map & 86.40 & 14 & 96.32 & 3 \\
\quad + monitor & 82.72 & 12 & 96.32 & 3 \\
\midrule
Static & 88.24 & 14 & 96.32 & 4 \\
\rowcolor{wash}\quad + probe & \textbf{88.60} & 13 & 96.32 & 4 \\
\quad + monitor \& memory & 83.09 & 14 & 96.32 & 4 \\
\quad + all three & 83.46 & 13 & 95.59 & 4 \\
\bottomrule
\end{tabular}}
\setlength{\tabcolsep}{0pt}
\settowidth{\dimen0}{\resulttab}
\setlength{\tabcolsep}{\dimexpr(\linewidth-\dimen0)/10\relax}
\resulttab
\caption{Success rate (SR) on 272 goals and incident counts.}
\label{tab:ablation}
\end{table}

With PF-Policy fixed, static adaptation raises ATR success from 90.44\% to 93.75\% with seven incidents in either setting (Figure~\ref{fig:effects}). The gain persists at an earlier checkpoint (+2.57 points, Supplement~\ref{app:policy}). At the selected checkpoint, 13 goals switch to success and four to failure. The mean energy change per attempt is $-0.34$\,kJ (95\% interval $[-0.71,0.01]$). Early termination can reduce measured energy. In Figure~\ref{fig:overview}, the successful run uses 12.11\,kJ and the stalled run 10.19\,kJ.

Static adaptation contributes 1.84 of the quadruped's 2.21-point gain. The remaining 0.37 points come from a probe near a thin pole. A rigid return blocks just that patch, leaving a viable detour. Extending local failures to whole terrain classes can remove useful routes. With monitoring and class memory, success falls from 88.24\% to 83.09\% (Table~\ref{tab:ablation}). 

The UGV illustrates why the paired analysis matters. Its success rate stays at 96.32\% across raw, static and probing conditions. The raw and adapted maps share 261 successes. Static adaptation gains an ice goal and loses a thin-pole goal, with one additional incident. Probing leaves all 272 outcomes unchanged relative to static adaptation. Direct probe charges account for less than 0.3\% of energy on each platform that probes (Supplement~\ref{app:platform}).

\section{Discussion and Outlook}
All three platforms reuse the terrain decision rules with separate calibration. On the ATR, the matched comparison isolates flipper commands and the physical descent demonstrates PID tracking of the learned plan. The ATR suite informed checkpoint selection. Paired intervals treat goals on the same map as independent. Fresh maps and repeated hardware runs would extend these results.

The rock patch in Figure~\ref{fig:harness} illustrates a trade-off. Filtering the local input preserves the ramp profile, yet physical rocks remain in the scene. The thin-pole case suggests a way to focus sensing. A probe may help most where a different contact outcome would change the route and a detour is still available. Future work could use the cost of that detour to decide when to probe.

\section{Conclusion}
TerraPlan lets a robot select a crossing by its expected cost while retaining the terrain profile needed to execute it. For the ATR, PF-Policy turns that profile and a route subgoal into a coordinated path and flipper plan. On the ATR selection suite, the learned planner reaches 93.75\% of goals. Holding it fixed, terrain adaptation adds 3.31 percentage points. Updating terrain costs during routine mapping could extend this approach to unfamiliar ground.

\clearpage
\bibliographystyle{named}
\bibliography{refs}

\onecolumn
\appendix
\setlength{\parskip}{2pt}
\fontsize{11pt}{13pt}\selectfont
\noindent{\Large\bfseries TerraPlan \quad Supplementary Material}\par
\medskip
\raggedbottom
\section{From Trials to Labelled Windows}
\label{app:data}
\paragraph{Settling records.}
The FTR-Bench collector runs on Isaac Sim through Isaac Lab. Four batches record 41 frames per trial. We record world position, a unit quaternion and the realised front and rear angles as $\xi_i=(x,y,z,q_w,q_x,q_y,q_z,a_f,a_r)$. Trial and frame IDs identify each quasi-static pose.

\paragraph{Screening for quasi-static poses.}
At frame $i$, we transform points on the main tracks and flippers into world coordinates using the recorded configuration. We sample at 25\,mm intervals along the tracks and 20\,mm along the flippers. A point within 30\,mm of the local terrain elevation counts as an estimated contact. Let $\mathcal P_i$ be the planar convex hull of these contacts and $o_i$ the projected robot origin, a proxy for the projected centre of mass. A missing or degenerate hull fails. Otherwise frame $i$ passes if
\[
o_i\in \mathcal P_i,\quad |\mathcal P_i|\ge0.05\,{\rm m}^2,\quad
\max(|\phi_i|,|\theta_i|)\le75^\circ ,
\]
where $\phi_i$ and $\theta_i$ denote roll and pitch.

\paragraph{Frame selection.}
Let $\chi_i$ indicate a pass at frame $i$. With zero-based indexing, the retained frame is
\[
 t^*=\min\left\{t\in\{0,\ldots,31\}:\sum_{i=t}^{t+9} \chi_i=10\right\}.
\]
In the example in Figure~3b, frames 16--25 qualify and frame 16 supplies the label. We verified that the retained pose equals the first stored pose of the passing window for all 32,210 candidates in the first shard of each of the four batches combined. This test captures persistent support and permits some drift.

\paragraph{Connecting neighbouring poses.}
For candidates $\mathcal C_j$ near route station $j$, dynamic programming combines route and heading errors $d_j$ with transition costs $e$ including flipper changes. For admissible edges,
\begin{equation}
D_j(v)=d_j(v)+\min_{u\in\mathcal C_{j-1},u\to v}
 \left[D_{j-1}(u)+e(u,v)\right].
\end{equation}
The direct graph uses A* with Euclidean distance to the goal. Its edges allow at most $18^\circ$ per flipper and $20^\circ$ of body turn. With $\Delta s$ in metres and $\Delta a$ in degrees the added gradient cost is
\begin{equation}
2\left[\frac{\|\Delta a\|_\infty}{90\max(\Delta s,10^{-9})}-1\right]_+^2 .
\end{equation}
For a 10\,cm edge, changing one flipper by $9^\circ$ incurs zero gradient penalty, while a change of $18^\circ$ adds 2. Interpolated poses carry no support label. Search settings are archived by pipeline, not by window.

\paragraph{Coordinates and labels.}
With planar rotation $\operatorname{Rot}$, transform world positions $X_j$ and yaws $\Psi_j$ by $p_j^{xy}=\operatorname{Rot}(-\Psi_0)(X_j-X_0)$ and $\psi_j=\operatorname{wrap}(\Psi_j-\Psi_0)$. Keep both flipper angles. The 20,909 main windows include 773 negatives. Chassis contact adds 22 negatives. Of 100,800 future stations, 97,472 have imitation labels. The remaining 3,328 are masked.

\par\medskip
\noindent\begin{minipage}{\linewidth}\small
\hrule\medskip
\textbf{Algorithm 1\quad Window construction and supervision}\par\smallskip
\begin{tabular}{@{}r p{.89\linewidth}@{}}
1 & Test terrain contact, support and tilt in frames 0--40.\\
2 & Find the first ten consecutive passes. Save the first pose of that run with its trial ID and frame index, or skip the trial if no run qualifies.\\
3 & Apply dynamic programming on route stations and A* for direct graph queries. Mark interpolated states.\\
4 & Match each source pose to its trial and frame. Check direction, support and transitions. Drop duplicates and unreviewed sequences.\\
5 & Anchor at station 0, crop both maps and set $g=p_K$.\\
6 & Mask padding. Fit feasibility on both classes and imitate demonstrations only.
\end{tabular}\par\medskip\hrule
\end{minipage}
\clearpage
\noindent{\Large\bfseries TerraPlan \quad Supplementary Material}\par
\medskip
\section{Learning Paths and Flipper Trajectories}\label{app:paths}
\paragraph{What transfers between stages.}
Joint pretraining uses flipper supervision to shape the path representation. After 24 epochs (5,040 AdamW updates at $3\times10^{-4}$), the path predictor stays fixed. The four flipper experts replace the five training proposals. At deployment one expert predicts the entire angle sequence along the frozen predictor's path.

\paragraph{Path representation.}
We encode two elevation scales as $4\times4$ bird's-eye-view tokens, then append goal and state tokens of width 96. The state embeds $(K-12)/12$. We concatenate the flattened tokens and $(g,a_0,K/12)$ and apply a projection, layer normalisation and GELU. The resulting 96-dimensional context $z$ feeds a shared $98$--$64$--$5$ decoder with input $(z,u_j,j/12)$. It predicts three residuals and two angle increments bounded by $18^\circ$ via scaled tanh. The proposal head samples the centreline and offsets of $\pm0.2$\,m on both maps.

\paragraph{Training signals.}
\label{app:objective}
Let $y=1$ for demonstrations and $y=0$ for feasibility negatives. Both classes train feasibility. For $j=1,\ldots,12$, the valid prefix mask is $m_j=1[j\le K]$. Imitation uses $y m_j$ and excludes body height, roll and pitch.

Let $h$ denote elementwise smooth L1 with unit transition, and $\langle\cdot\rangle_m$ the average over valid steps and component dimensions. For a predicted trajectory with errors in metres and radians, the positive-window loss is
\begin{align}
L_{\rm path}={}&0.35\langle h(e_{xy}/0.1)\rangle_m
 +0.15\langle h(e_\psi/0.2)\rangle_m \nonumber\\
 &+\langle h(e_a/0.2)\rangle_m .
\end{align}
Both predictors use wrapped heading errors. Candidate distance $d_k$ averages $h(e_a/0.18)+0.5h(\Delta e_a/0.14)$ from zero initial error. The four alternatives incur their minimum distance plus 0.025 times their mean. The prior targets $\operatorname{softmax}(-d/0.12)$ over all five candidates.

We sum both path losses, demonstration loss, prior cross-entropy (0.3), balanced feasibility (0.25) and auxiliary losses (0.1) for velocity on noisy actions and feasibility in both backbones. Inference uses the deterministic path head.

\paragraph{Flipper planner inputs.}
Two $9\times9$ grids of mean, extrema and validity (648 values), four 41-point profiles and state yield 832 entries. To match initial weights we repeat the first 324 entries and append three zeros. We standardise, clamp to $[-10,10]$ and mask missing history.

In the second stage, $m$ marks supervised steps. Define $m'_j=m_jm_{j-1}$ for $j\ge2$. With angle errors $e_{kj}$ in radians,
\begin{align}
L_k={}&\langle h(e_k/0.18)\rangle_m
 +0.25\langle h(\Delta e_k/0.14)\rangle_{m'},\\
L_{\rm mix}={}&\operatorname{Avg}_w\sum_k r_k(L_k-0.1\log\pi_k)\nonumber\\
&+0.02\sum_k\bar\pi_k\log(4\bar\pi_k)
 +0.1L_{\rm terrain}+L_{\rm hold}.
\end{align}
The weighted mean uses source-specific weights, including 16 for teacher rows. $\bar\pi$ is the batch mean. The terrain head predicts six geometric types in two regions (level, rising or falling edge, rising or falling slope, and mixed). The hold term is binary cross-entropy. Both terms ignore missing labels.

\clearpage
\noindent{\Large\bfseries TerraPlan \quad Supplementary Material}\par\medskip
\subsection*{From Teacher Runs to Flipper Targets}
\paragraph{Offline collection and training.}
During collection the SAC teacher controls the flippers while the planner logs observations. We store the issued commands and align them with the logged queries before optimisation. Training starts from the level-corrected student checkpoint and reads the resulting dataset. Deployment runs the path predictor and flipper planner.

\paragraph{Teacher training courses.}
We train SAC in MuJoCo on separate tiles. Arrivals comprise 261/267 mixed trials with oracle routes, 114/120 height fields and 3/40 stairs. We record 46 stalls and three safety stops. Each of six families (two bump heights, waves, narrow and wide rails, stepping stones) has 20 fields on 5\,cm grids with $3.8\times2$\,m cores. Stairs have 4--7 steps of rise $h=8$--12\,cm and depth $h/\tan\theta$ for $\theta=18$--$46^\circ$.

\paragraph{Aligning actions to locations.}
The 378 successful runs yield 43,424 labelled queries. For a tracking query at $s(t)=2.00$\,m, the first and fifth waypoints use the first commands at or beyond 2.02 and 2.50\,m. The same spatial offset therefore selects different time indices when the vehicle slows. We clip at the final recorded sample. Outside tracking, only the current command contributes.

\par\medskip
\noindent\begin{minipage}{\linewidth}\small
\textbf{Worked example \quad Distance-indexed supervision}\par\smallskip
\begin{tabular*}{\linewidth}{@{\extracolsep{\fill}}lrrrrr@{}}
\toprule
Waypoint $j$ & 1 & 2 & 3 & 4 & 5\\
\midrule
Distance ahead (m) & 0.02 & 0.14 & 0.26 & 0.38 & 0.50\\
Teacher distance (m) & 2.02 & 2.14 & 2.26 & 2.38 & 2.50\\
\bottomrule
\end{tabular*}
\smallskip
At the third waypoint, the target is the first recorded command at or beyond 2.26\,m. A pause before the step delays this sample in time while preserving its position along the route.
\end{minipage}

\paragraph{Level-ground supervision.}
We identify level ground by a fully observed profile with less than 2.5\,cm relief between 0.65\,m behind the vehicle and 1.30\,m ahead. We add 44,677 corrective queries. The filtering rule masks supervision on 5,808 supplemental rows with non-hold first targets beyond $5^\circ$ and keeps the original demonstrations. Corrective labels zero the first target on non-hold turns and level sections. Teacher labels retain level-ground commands and zero the first target on non-hold turns.

\paragraph{From targets to a plan.}
Each query supplies up to 12 pairs of flipper angles. We apply the same validity mask to every expert and evaluate first differences only between adjacent valid targets. This prevents the padded tail of a short plan from introducing a spurious command to lower the flippers. At inference the router selects one sequence and the tracking controller executes its prefix before the next planning update.

\paragraph{Expert predictions and routing.}
Two 64-unit SiLU layers encode the current observation. Their output and the 32-unit GRU state form the 96-dimensional input to four $96$--$64$--$24$ predictors. Each predicts 12 pairs. A linear router selects one predictor and a separate logit controls holding. We trained 120,145 parameters in the flipper planner on 137,218 eligible rows for 9,696 updates.

\paragraph{Optimiser.}
We perturb three copies of the level-corrected head by 2\% of each tensor's standard deviation. Routing starts uniform. AdamW uses batch 256, decay $10^{-3}$, gradient cap 1 and cosine schedule $10^{-4}$ to $2.5\times10^{-5}$. Each row appears at least 18 times. Final partial-epoch routing shares are 23.5, 17.1, 33.9 and 25.5\%.

\par\medskip
\noindent\begin{minipage}{\linewidth}\small
\hrule\medskip
\textbf{Algorithm 2\quad Distilling spatial commands}\par\smallskip
\begin{tabular}{@{}r p{.89\linewidth}@{}}
1 & Log commands from successful SAC runs on training goals.\\
2 & Accumulate planar travel from logged positions.\\
3 & During tracking, take the first teacher sample with $s\ge s(t)+\max(0,0.12j-0.10)$ metres at valid step $j$.\\
4 & Else use only the first target. Use a zero first target on non-hold turns and keep level sequences.\\
5 & Build causal histories within each episode.\\
6 & Fit four experts with detached responsibilities in $L_{\rm mix}$.\\
7 & Apply actuator limits to the top expert's valid prefix.
\end{tabular}\par\medskip\hrule
\end{minipage}

\clearpage
\section{Where the Policy Helps}\label{app:policy}
\renewcommand{\thetable}{S\arabic{table}}
\paragraph{Transfer to geometric courses.}
To separate local traversal from semantic route choice, we disable semantic adaptation and share route steering. We rebuild four Isaac terrain families as MuJoCo height fields and use each course's arrival criterion. On 163 shared courses PF-Policy completes 95.09\%, including every rough-ground case and 48 of 49 rails. The largest improvement over Geo-FMP occurs on rails, where the difference is four runs. FTR-SAC leads overall by two runs, both accounted for by rails and stepping stones. Table~\ref{tab:tiles} reports these courses separately from the 272 navigation goals.

\par\smallskip
\noindent\begin{minipage}{\linewidth}\centering\small
\begin{tabular*}{\linewidth}{@{\extracolsep{\fill}}lrrrr@{}}
\toprule
Terrain & Trials & Geo-FMP & FTR-SAC & PF-Policy\\
\midrule
Rough &16&100.00&100.00&100.00\\
Waves &49&95.92&95.92&95.92\\
Rails &49&89.80&100.00&97.96\\
Stepping stones &49&91.84&91.84&89.80\\
\midrule
Total &163&93.25&96.32&95.09\\
\bottomrule
\end{tabular*}
\captionof{table}{Success rate (\%) with route steering fixed. The total weights each trial equally.}\label{tab:tiles}
\end{minipage}
\paragraph{Typical motion and peak loads.}
On matched successes, PF-Policy records the lowest mean vertical speed magnitude, roll rate, yaw rate and time (Table~\ref{tab:motionfull}). Relative to Geo-FMP it reduces mean traversal time by 3.2\,s and yaw-rate magnitude by 9.1\%. Geo-FMP has the lowest mean pitch-rate magnitude and FTR-SAC has the smallest peak rates and accelerations. These metrics distinguish sustained body motion from brief loads.

The common set contains 198 goals completed by Geo-FMP, FTR-SAC, the selected policy with static adaptation and three earlier configurations (raw, WVN and ROAM). This fixed subset holds terrain difficulty constant across controllers. Table~1 uses all goals for success and this intersection for motion.

\par\medskip
\noindent\begin{minipage}{\linewidth}\centering\small
\renewcommand{\arraystretch}{1.10}
\setlength{\tabcolsep}{2pt}
\def\resulttab{\begin{tabular}{lrrrrrrr}
\toprule
Policy & APS & AHS & MAS & MLS & Roll & Yaw & Time \\
\midrule
Geo-FMP & \textbf{.0248} & .0133 & .642 & 6.66 & .0133 & .0362 & 60.8 \\
FTR-SAC & .0256 & .0111 & \textbf{.635} & \textbf{5.82} & .0120 & .0341 & 57.9 \\
\rowcolor{wash}PF-Policy & .0263 & \textbf{.0106} & .641 & 6.17 & \textbf{.0114} & \textbf{.0329} & \textbf{57.6} \\
\bottomrule
\end{tabular}}
\setlength{\tabcolsep}{0pt}
\settowidth{\dimen0}{\resulttab}
\setlength{\tabcolsep}{\dimexpr(\linewidth-\dimen0)/16\relax}
\resulttab
\captionof{table}{Motion on 198 matched runs. APS averages $|\omega_y|$. MAS and MLS average the per-run peaks of $\|\omega\|_1$ and $\|\ddot p\|_1$ (50\,Hz).}
\label{tab:motionfull}
\end{minipage}

\paragraph{Does adaptation help both checkpoints?}
Changing only the input map improves success by 2.57 points on the earlier checkpoint and 3.31 points on the selected checkpoint (Table~\ref{tab:cross}). The direction agrees across the two training variants. Across the 40 maps, the selected policy gains on eight, ties on 29 and loses on three. It gains 13 individual goals and loses four. The two checkpoints use different training data, so the within-row comparison isolates the map change.
\paragraph{Paired motion measurements.}
We compare each method's per-run mean absolute vertical speed on the same 198 goals. At the precision of the archived metrics, PF-Policy is lower on 167 goals against Geo-FMP and 121 against FTR-SAC. Each comparison includes two ties. In Figure~5 we time the interval between the first logged samples reaching 6 and 7.5\,m of cumulative planar travel. Excluding this example, mean absolute pitch rates on the nine remaining deep-mud goals are 0.01260, 0.01347 and 0.01365\,rad/s for Geo-FMP, FTR-SAC and PF-Policy, respectively.

\par\medskip
\noindent\begin{minipage}{\linewidth}\centering\small
\begin{tabular*}{\linewidth}{@{\extracolsep{\fill}}lrrr@{}}
\toprule
Arm model & Raw (\%) & Static (\%) & Gain (pp)\\
\midrule
Earlier &88.24&90.81&+2.57\\
Selected &90.44&93.75&+3.31\\
\bottomrule
\end{tabular*}
\captionof{table}{ATR success on 272 goals. Each row compares two map inputs at a fixed checkpoint.}
\label{tab:cross}
\end{minipage}

\paragraph{Paired policy comparisons.}
Compared with Geo-FMP the selected flipper policy reaches 20 additional goals and misses three previously reached goals. Against FTR-SAC these counts are eight and four. The net gains of 17 and four goals yield the 6.25 and 1.47 percentage points reported in Section~4.3.

\clearpage
\section{Reusing a Platform Table on New Maps}\label{app:platform}
\paragraph{What is collected once.}
On each of 40 training maps we log 30 straight 4\,m drive attempts each for the quadruped and UGV and eight goal-directed ATR attempts with flattened terrain memory. At 0.5\,s intervals we associate position and cumulative actuator energy with projected labels. The 320 ATR and 1,200 runs per other platform produce one table per platform. Evaluation uses 40 separate maps. The raw, static and probing variants share these maps.

\paragraph{What each new map needs.}
We sample four headings from six positions chosen for clearance (0.8\,m height, $90^\circ$ field of view). We project SAN predictions from the RELLIS-3D and RUGD vocabularies onto a 0.1\,m grid. A non-surface class wins if its strongest vote share reaches 25\%. Otherwise we use the overall winner. Each test map supplies geometry and registered views. Test drives supply no calibration labels.

\paragraph{Class statistics.}
Let $n_c$, $J_c$ and $d_c$ denote samples, energy and distance for class $c$. Let $F_c$ count stalls, timeouts and safety stops assigned 0.4\,m ahead of the final position. For reference class $r=\arg\max_c n_c$, we use
\[
 \rho_c=\frac{J_c/d_c}{J_r/d_r},\qquad
 b_c=\frac{F_c}{\max(n_c/4,1)}-\frac{F_r}{\max(n_r/4,1)}.
\]
The rate measures excess events per two seconds of exposure and can exceed one. Distances of at most 0.5\,m receive no surcharge. With fewer than eight samples we retain geometry. A $3\times3$ opening removes isolated blocked cells. The ATR uses 0.2\,m planning cells. The other platforms use 0.1\,m cells and test smoothness on $3\times3$ neighbourhoods with one-cell Gaussian scale.

\paragraph{Reading Figure 2.}
For the ATR, the rock label gives $1/(84/4)-0.00451=0.0431$, below the filtering threshold. The corresponding quadruped and UGV rates exceed the blocking threshold. Of the 544 reset cells, 388 carry the rock label, 143 rock-bed, 12 grass and one puddle. The map retains 102 raised cells in the region. The physical terrain remains unchanged.

\paragraph{Local feedback.}
For non-surface classes with a table entry, fewer than 30 samples or $0.05\le b_c<0.25$ triggers a check on approach. The robot probes each connected patch at most once per map. Simulated contact detects rigid cores with probability 0.9 and uses $\pm20\%$ sinkage noise. In a thin-pole trial a rigid return at 11.02\,s causes the quadruped to block the patch and reach the goal by another route. The UGV retains its success rate.

\paragraph{Probe accounting.}
The simulator adds 4\,s and 60\,J for a leg probe or 25\,J for slow wheel motion. These fixed charges correspond to assumed averages of 15 and 6.25\,W over the interval. We count 13 probes in 12 quadruped trials and 21 in 19 UGV trials. Averaged over 272 attempts per platform, the charges contribute 2.87 and 1.93\,J respectively, below 0.3\% of logged energy on each platform. These are accounting contributions at fixed trajectories. The energy spent on replanned routes remains in the actuator integral.

\par\medskip
\noindent\begin{minipage}{\linewidth}\small
\begin{tabular*}{\linewidth}{@{\extracolsep{\fill}}lrrrrr@{}}
\toprule
Platform & No probe & One probe & Two probes & Total probes & Direct cost (J)\\
\midrule
Quadruped & 260 & 11 & 1 & 13 & 780\\
Wheeled UGV & 253 & 17 & 2 & 21 & 525\\
\bottomrule
\end{tabular*}
\captionof{table}{Probe counts over 272 goals per platform. The first three numeric columns count trials. The last two columns count actions and sum their direct energy charges.}
\end{minipage}

\paragraph{Interpreting the charge.}
In the quadruped logs, only $12/272=4.41\%$ of attempts include a probe. The corresponding share is $19/272=6.99\%$ for the UGV. At fixed actions, even doubling the charge would add just 2.87 and 1.93\,J per attempt. The navigation effect depends on the local decision. In the pole example, the patch changes from uncertain to blocked and the alternative route remains open.

\end{document}